\documentclass[conference]{IEEEtran}
\IEEEoverridecommandlockouts

\usepackage{cite}
\usepackage{amsmath,amssymb,amsfonts}
\usepackage{graphicx}
\usepackage{textcomp}
\usepackage{xcolor}
\usepackage{booktabs}
\usepackage{array}
\usepackage{url}
\usepackage{tikz}
\usetikzlibrary{arrows.meta,positioning,fit,backgrounds,calc}
\usepackage[caption=false]{subfig}
\usepackage{eso-pic} 

\newcommand{\bv}{\mathbf{v}}
\newcommand{\bp}{\mathbf{p}}
\newcommand{\bn}{\mathbf{n}}
\newcommand{\bu}{\mathbf{u}}

\begin{document}
\AddToShipoutPictureBG*{\AtPageLowerLeft{\raisebox{16pt}{\makebox[\paperwidth]{%
\parbox[b]{0.86\paperwidth}{\centering\scriptsize
\copyright~2027 IEEE. Personal use of this material is permitted. Permission
from IEEE must be obtained for all other uses, in any current or future media,
including reprinting/republishing this material for advertising or promotional
purposes, creating new collective works, for resale or redistribution to servers
or lists, or reuse of any copyrighted component of this work in other works.}}}}}

\title{Goal-Directed Monocular Navigation for a Micro-Aerial Vehicle
in Unknown Indoor Clutter}

\author{\IEEEauthorblockN{Yasin Hasanpoor}
\IEEEauthorblockA{Safe Autonomous Systems Laboratory\\
Department of Mechanical Engineering\\
Stevens Institute of Technology, Hoboken, NJ, USA\\
yhasanpo@stevens.edu}
\and
\IEEEauthorblockN{Hamidreza Jafarnejadsani}
\IEEEauthorblockA{Safe Autonomous Systems Laboratory\\
Department of Mechanical Engineering\\
Stevens Institute of Technology, Hoboken, NJ, USA\\
hjafarne@stevens.edu}}

\maketitle

\begin{abstract}
Micro aerial vehicles (MAVs) are well suited to indoor inspection because
they are small and agile. In GPS-denied indoor spaces, size, weight, and
power limits make a single forward RGB camera an appealing sensor. This
paper presents a layered navigation system that flies a small quadrotor
to a commanded position through unknown clutter using only a monocular
camera. Obstacle geometry and position are not given. Each image is
turned into metric depth with a learned estimator inherited from Depth
Anything~V2, then reduced to five range readings. A learned policy
proposes a velocity; a short memory, a motion-primitive scorer, and a
control-barrier filter then keep the vehicle off obstacles. In
simulation, the stack reaches the goal in $72.0\%$ of cluttered flights,
versus $28.3\%$ for a policy trained on raw RGB images and $61.0\%$ for a
keep-out filter that treats camera ranges as exact (collision-free
arrivals: $64.7\%$ versus $17.0\%$ and $52.7\%$).
\end{abstract}

\begin{IEEEkeywords}
Aerial robotics, monocular depth, control barrier functions, motion primitives,
reinforcement learning, obstacle avoidance.
\end{IEEEkeywords}

\section{Introduction}\label{sec:intro}

Autonomous navigation in GPS-denied indoor spaces is a core capability
for search-and-rescue, inspection, and service
robotics~\cite{arafat2023}. Micro aerial vehicles are attractive for
these tasks because of their agility and small footprint, but their
size, weight, and power (SWaP) budgets discourage heavy sensors. They can
enter rooms that are unsafe or unreachable for
people~\cite{weiss2011,santamaria2018}, and they must fly to a commanded
position without a prior map of the obstacles.

Stereo cameras and LiDAR have been used successfully on larger
platforms~\cite{falanga2017,foehn2022}. A single monocular camera is an
appealing alternative because it is cheap and light. Recent visual
foundation models such as Depth Anything~\cite{yang2024cvpr,yang2024}
can infer metric geometry from ordinary RGB frames, which makes
monocular indoor flight more realistic than it was a few years ago.

Approaches for vision-based MAV navigation have followed three lines.
Vision-inertial systems localize the vehicle
indoors~\cite{weiss2011,santamaria2018,loianno2017}, but localization
alone does not say how to dodge unmapped obstacles. Another line of
work maps a raw RGB image straight to a flight command using an
end-to-end network, without first estimating depth or free space.
DroNet~\cite{loquercio2018} is a well-known example of
that approach~\cite{ross2013,loquercio2021,kaufmann2020}: these policies
can fly well in some settings, yet they hide free space inside a
network, so a safety filter is hard to attach and range error is never
made explicit. Geometric planners and barrier
filters~\cite{florence2017,zhou2019,oleynikova2017,ames2019,tayal2024}
keep perception and control separate, but on a monocular MAV they are
usually tuned independently, so the planner and the keep-out filter can
disagree about how much a range reading may be trusted. Table~\ref{tab:related}
places this paper among those systems. The gap we address is indoor,
goal-directed flight with \emph{only} a forward RGB camera, when
obstacle geometry and position are unknown and depth is imperfect.

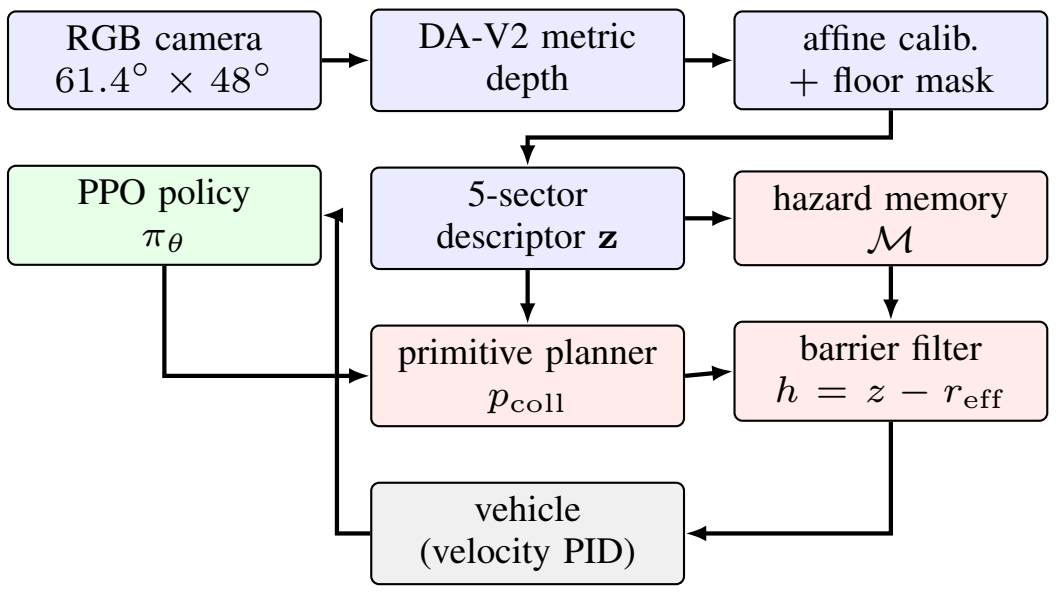
\begin{figure}[t]
\centering
\begin{tikzpicture}[
  font=\scriptsize,
  box/.style={draw, rounded corners=1.5pt, align=center, inner sep=2.4pt,
              minimum height=6.2mm, text width=19mm},
  perc/.style={box, fill=blue!8},
  safe/.style={box, fill=red!8},
  pol/.style={box, fill=green!10},
  ar/.style={-{Latex[length=1.4mm]}, thick}]

\node[perc] (cam)  {RGB camera\\$61.4^\circ\times48^\circ$};
\node[perc, right=3.2mm of cam] (dep) {DA-V2 metric\\depth};
\node[perc, right=3.2mm of dep] (cal) {affine calib.\\$+$ floor mask};

\node[perc, below=3.6mm of dep] (sec) {5-sector\\descriptor $\mathbf{z}$};
\node[safe, right=3.2mm of sec] (mem) {hazard memory\\$\mathcal{M}$};

\node[pol, below=3.6mm of cam] (pol) {PPO policy\\$\pi_\theta$};
\node[safe, below=3.6mm of sec] (plan) {primitive planner\\$p_\mathrm{coll}$};
\node[safe, below=3.6mm of mem] (cbf)  {barrier filter\\$h=z-r_\mathrm{eff}$};

\node[box, below=3.6mm of plan, fill=gray!12] (veh) {vehicle\\(velocity PID)};

\draw[ar] (cam) -- (dep);
\draw[ar] (dep) -- (cal);
\draw[ar] (cal.south) -- ++(0,-1.8mm) -| (sec.north);
\draw[ar] (sec) -- (mem);
\draw[ar] (sec.south) -- (plan.north);
\draw[ar] (mem.south) -- (cbf.north);
\draw[ar] (pol.south) |- ($(plan.west)+(-2.2mm,0)$) -- (plan.west);
\draw[ar] (plan.east) -- (cbf.west);
\draw[ar] (cbf.south) |- ($(veh.east)+(2.2mm,0)$) -- (veh.east);
\draw[ar] (veh.west) -- ++(-2.2mm,0) |- (pol.east);
\end{tikzpicture}
\caption{Architecture. Blue: RGB to five ranges. Green: learned policy.
Red: memory, planner, and keep-out, which share one depth-error model.
The vehicle returns pose and velocity to the policy. Simulator obstacle
positions never enter this path.}
\label{fig:arch}
\end{figure}

We close that gap with a layered stack (Fig.~\ref{fig:arch}). A
foundation-model depth estimator turns each RGB frame into distances in metres. Those
distances are compressed into five view-directions that a person can read
as ``left / center / right, how far.'' A reinforcement-learning
policy~\cite{schulman2017} proposes a body velocity toward the goal. A
short memory, a chance-constrained primitive scorer, and a
control-barrier filter then correct that velocity. All three safety
layers use the \emph{same} fitted depth-error curve: far readings are
treated as less certain than near ones. The result is vision-based
navigation that uses only a monocular camera, with a learned policy and
an explicit keep-out---not a black-box map from pixels to commands.

The contributions are:
\begin{enumerate}
\item A monocular indoor stack that uses \emph{only} a forward RGB
      camera---no stereo, depth camera, or LiDAR. A one-time depth
      calibration and a floor mask clean what the camera sees. A short
      memory of recently seen obstacles, a motion-primitive planner, and
      a safety barrier then filter unsafe velocity commands, so free
      space stays explicit rather than hidden inside a network.
\item We combine a visual foundation model for metric depth with
      reinforcement learning and those explicit safety layers. Neither
      ingredient is new on its own; using them together for indoor
      flight with only a monocular camera is the methodological
      contribution.
\item In simulation the stack reaches the goal in $72.0\%$ of cluttered
      flights (collision-free arrivals $64.7\%$), versus $28.3\%$
      ($17.0\%$ collision-free) for a policy trained on raw RGB images
      and $61.0\%$ ($52.7\%$ collision-free) for a keep-out filter that
      treats camera ranges as exact. On environments the policy never saw
      in training, goal reaching remains $71.3\%$.
\end{enumerate}

Section~\ref{sec:related} reviews related systems.
Section~\ref{sec:problem} states the task.
Section~\ref{sec:method} describes the stack.
Section~\ref{sec:results} reports results.

\section{Related Work}\label{sec:related}

Table~\ref{tab:related} places this paper among the closest published
systems. It is a setting comparison, not a common score: speeds, sensors,
and tasks differ across rows.

\begin{table}[t]
\caption{Closest published systems (setting comparison, not a common
score). Sensing, method, and domain differ across rows.}
\label{tab:related}
\centering
\resizebox{\columnwidth}{!}{%
\setlength{\tabcolsep}{3.2pt}
\scriptsize
\begin{tabular}{@{}lccc@{}}
\toprule
Work & Sensing & Method & Domain \\
\midrule
Ross~\cite{ross2013} & RGB & imitation & forest \\
DroNet~\cite{loquercio2018} & RGB & CNN regression & urban streets \\
Loquercio~\cite{loquercio2021} & RGB & learned policy & high-speed wild \\
Deep drone racing~\cite{kaufmann2020} & RGB & domain-rand.\ policy & racing \\
Florence~\cite{florence2017} & depth & primitive scoring & high speed \\
Foehn~\cite{foehn2022} & vision & agile platform & racing \\
Chikhaoui~\cite{chikhaoui2022} & privileged state & PPO & urban sim \\
Bansal~\cite{bansal2019} & RGB & learned $+$ OC & indoor ground \\
\textbf{This work} & RGB (monocular) & PPO $+$ CBF $+$ primitives & indoor clutter \\
\bottomrule
\end{tabular}%
}
\vspace{-4pt}
\end{table}

\vspace{-2pt}
The RGB-only rows either fly outdoors at high speed or map images
straight to commands, with no keep-out that a designer can inspect. The
depth and privileged-state rows are not the indoor monocular setting.
High-speed forest and racing systems~\cite{loquercio2021,kaufmann2020,foehn2022}
therefore cannot be scored against Table~\ref{tab:main}. The only
architecture we reimplement under our protocol is a convolutional
policy that, like DroNet~\cite{loquercio2018}, maps a raw RGB image
directly to a velocity command, with no depth estimate, memory, or
keep-out. In the rest of this paper we call that baseline
\emph{DroNet-style RGB}. Proximal policy optimization (PPO) on privileged simulator
state~\cite{chikhaoui2022} is not a vision baseline. Learned perception
with an explicit trajectory cost appears in driving~\cite{zeng2019,zeng2020}
and on a ground vehicle~\cite{bansal2019}; we use the same idea---a
learned command plus an explicit geometric cost---on a monocular MAV.
This work sits on the last row of Table~\ref{tab:related}: indoor clutter,
a single RGB camera, a learned policy, and an explicit planner plus
barrier that all read the same range residual.

\section{Problem Statement and Environment}\label{sec:problem}

The vehicle must fly from a random start to a random goal
$\bp_g$ in a $6.0\times4.0\times2.5$\,m room. Obstacle count and
placement are unknown. \emph{Goal reaching} means the vehicle arrives at
the commanded position. \emph{Collision-free} means it does so with zero
contact. Pose and the goal are known; obstacle geometry and position
are not. All obstacle information comes from the camera.

\begin{figure}[t]
\centering
\includegraphics[width=0.92\linewidth]{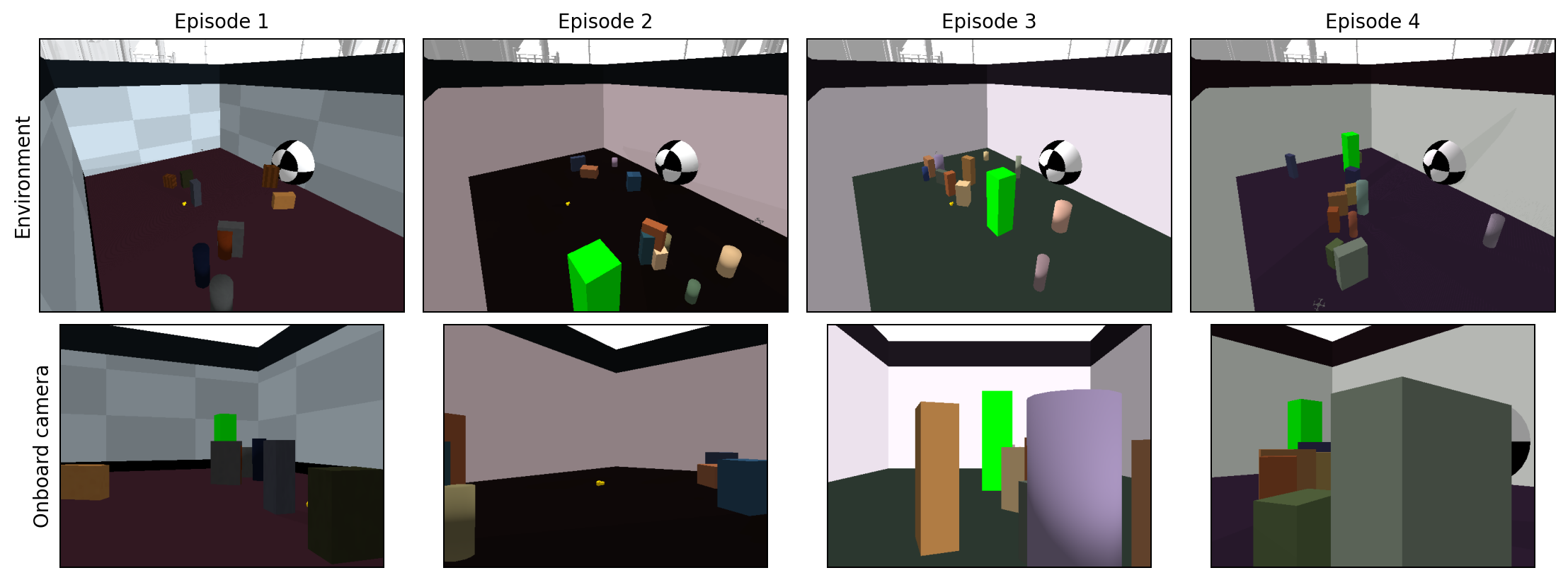}
\vspace{-4pt}
\caption{Randomized rooms. Appearance, layout, lighting, and start
heading change every episode.}
\label{fig:env}
\end{figure}

Simulation uses \texttt{gym-pybullet-drones}~\cite{panerati2021}. The
airframe matches a lightweight indoor quadrotor (mass $0.027$\,kg,
$v_{\max}=0.5$\,m/s, control at $48$\,Hz, yaw-rate limit
$60^\circ$/s, camera $61.4^\circ\times48^\circ$). Obstacles are boxes and
cylinders of random size, color, and texture. Domain randomization also
varies lighting, walls, floors, and the start heading, so the camera
often faces away from the goal (Fig.~\ref{fig:env}). \textbf{Cluttered}
is the training-like setting. \textbf{Unseen layouts} use a different
layout family, including a single navigable gap.

The policy outputs $\bu=(u_{fb},u_{lr},u_{\psi})\in[-1,1]^3$: body
forward and lateral velocity, and yaw rate. These map to a world-frame
velocity setpoint tracked by a cascaded PID,
\begin{equation}
\bv_w = v_{\max}\!\begin{bmatrix}\cos\psi & -\sin\psi\\ \sin\psi & \cos\psi\end{bmatrix}\!
        \begin{bmatrix}u_{fb}\\ u_{lr}\end{bmatrix},\qquad
\dot\psi_\mathrm{ref} = \omega_{\max} u_\psi ,
\label{eq:action}
\end{equation}
The policy does not command vertical speed. A separate inner loop holds
a commanded height above the ground, so the vehicle stays at a roughly
constant altitude during navigation and goes around obstacles in the
horizontal plane rather than being flown over them.

\section{Method}\label{sec:method}

Fig.~\ref{fig:arch} is the pipeline. Each RGB frame is turned into five
ranges; a learned policy proposes a velocity; memory, the planner, and
the barrier then modify that command. Those three safety blocks share
one range-error model, so they agree on how much a camera reading may be
trusted. We use this layout because treating ranges as exact, or using
relative depth without calibration, failed on this indoor camera.

\subsection{From RGB to five ranges}
\begin{figure}[t]
\centering
\includegraphics[width=0.78\linewidth]{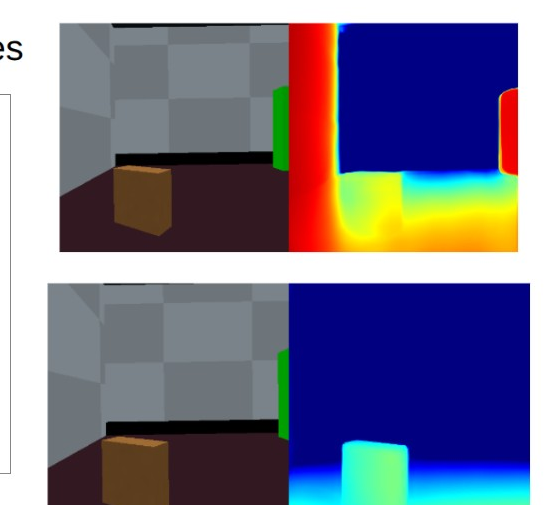}
\caption{Same RGB frame and camera distance. Top: MiDaS relative depth
smears the box into the wall. Bottom: Depth Anything~V2 Metric-Indoor
segments the box as a distinct surface. Warm colors are nearer.}
\label{fig:midas}
\end{figure}

We compared two frozen monocular depth estimators on the same indoor
frames. MiDaS~\cite{ranftl2020} is a relative-depth network: it ranks
pixels as nearer or farther but is not trained to output distance, and in
this room it often smears walls and corners into one field. On the box
in Fig.~\ref{fig:midas}~(top) the predicted depth does not follow the
object. Depth Anything~V2 Metric-Indoor
Base~\cite{yang2024} is a larger indoor-metric foundation model (more
parameters, and trained to output distances in metres rather than relative rank). On the same scene and camera distance
(Fig.~\ref{fig:midas}, bottom) it recovers the box as a distinct
surface. After the same affine fit, sector correlation against true
range rises from $0.54$ (MiDaS) to $0.80$ (DA-V2); Table~\ref{tab:perc}
records the later design choices. We therefore freeze DA-V2 and never
retrain it. A one-time scale correction, a floor mask, and a five-sector
reduction follow so later blocks never see a dense image. Depth is
queried every two control steps and held in between.

The affine map
\begin{equation}
\hat z(u,v) = a\, d_\mathrm{raw}(u,v) + b
\label{eq:affine}
\end{equation}
is fitted once, offline, on held-out obstacle pixels ($a,b$ in
Table~\ref{tab:hyper}). A live per-frame floor fit wandered and collapsed
correlation to $0.145$; the frozen coefficients raise it to $0.90$.

Floor pixels dominate near-range statistics if they are left in. A
pixel is labeled floor when it is farther than the pinhole floor plane
by a small height margin plus one standard deviation of range error,
\begin{equation}
\hat z(u,v) \;>\; z_\mathrm{floor}(u,v) - \frac{h_m}{\cos\theta}
                 - k_\mathrm{m}\,\sigma(\hat z),
\label{eq:floormask}
\end{equation}
with a height margin $h_m$ and $k_\mathrm{m}=1$ (Table~\ref{tab:hyper}).
Only returns \emph{behind} the floor are removed, so a crate on the floor
survives. Masking keeps most obstacle pixels; without it sector
correlation falls from $0.90$ to $0.50$ (Table~\ref{tab:perc}).

\begin{figure}[t]
\centering
\includegraphics[width=0.92\linewidth]{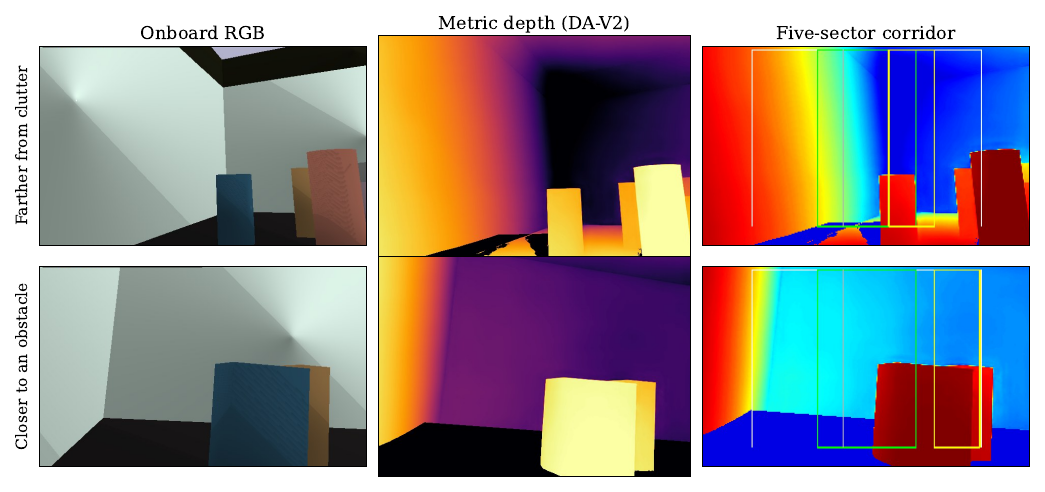}
\vspace{-4pt}
\caption{Onboard RGB, calibrated metric depth, and the five sectors at
two ranges in one flight.}
\label{fig:perception}
\end{figure}

The masked image is reduced to $N{=}5$ sectors across the central
$70\%$ of the image~\cite{florence2017}. The third percentile in each
sector is a robust near-range for the barrier; the $70$th percentile is
a more optimistic clearance for the policy. Bearings follow the pinhole
map
\begin{equation}
\vartheta_i = \arctan\!\big[(x_i - \tfrac{1}{2})\,2\tan(\alpha_h/2)\big],
\label{eq:bearing}
\end{equation}
with unit directions $\bn_i=(\cos\vartheta_i,-\sin\vartheta_i)$ pointing
toward the obstacle. Fig.~\ref{fig:perception} shows the pipeline in
flight.

\subsection{One range-error model for every safety layer}
On held-out frames we fit how wrong the calibrated depth is at each
range $z$:
\begin{align}
\sigma(z) &= \sigma_0 + \kappa z^2, \label{eq:sigma}\\
\beta(z)  &= \beta_0 + \beta_1 z. \label{eq:bias}
\end{align}
$\sigma(z)$ is the spread of the residual; $\beta(z)>0$ means the
network reads \emph{farther} than truth (the dangerous direction). The
quadratic form follows RGB-D noise models~\cite{nguyen2012}. The four
coefficients are least-squares fits: we bin residual standard deviation
and mean versus true range on held-out obstacle pixels, then fit
\eqref{eq:sigma}--\eqref{eq:bias} (numerical values in
Table~\ref{tab:hyper}). The planner, the barrier, and the memory all
inflate their keep-out with this pair, so they cannot drift apart in how
much they trust a reading.

\begin{table}[t]
\caption{Perception choices versus true range in the same five sectors.
Correlation is Pearson's $r$.}
\label{tab:perc}
\centering
\setlength{\tabcolsep}{3.2pt}
\footnotesize
\begin{tabular}{@{}lc@{}}
\toprule
Perception variant & Sector $r$ vs.\ GT \\
\midrule
Relative depth (MiDaS) $+$ best affine     & $0.54$ \\
DA-V2, live per-frame floor-fit            & $0.145$ \\
DA-V2, fixed affine, no floor mask         & $0.50$ \\
DA-V2, fixed affine, one-sided mask (used) & $\mathbf{0.90}$ \\
\bottomrule
\end{tabular}
\vspace{-4pt}
\end{table}

\subsection{Memory, primitives, and keep-out}
When the vehicle closes to about half a metre, the obstacle fills the
frame or leaves it, and the five ranges then look \emph{clear} exactly
when the threat is greatest. We keep a short set of body-frame tokens
$\mathcal{M}$, dead-reckoned by the vehicle's own motion,
\begin{equation}
\boldsymbol\xi_j \leftarrow R(-\omega\,\Delta t)\big(\boldsymbol\xi_j - \bv_b \Delta t\big),
\label{eq:memprop}
\end{equation}
inserted inside $1.6$\,m, merged within $0.22$\,m, and expired after
$\tau=1.2$\,s. Tokens still in view and contradicted by live depth are
deleted; tokens that have left the image are kept.

Following~\cite{florence2017} we score $M$ constant-command
primitives over $T$ with a first-order velocity lag
$\tau_v$
\begin{equation}
\dot{\bp} = \bv,\qquad \dot{\bv} = \tfrac{1}{\tau_v}\big(v_{\max}\bu^{(m)} - \bv\big).
\label{eq:lag}
\end{equation}
Collision chance against each remembered or unprojected point is
\begin{equation}
p_{k,o} = \tfrac{1}{2}\Big[1 - \mathrm{erf}\Big(
   \frac{\lVert \bp_k - \bp_o\rVert - r_\mathrm{eff}}{\sqrt{2}\,s_{k,o}}\Big)\Big],
\label{eq:pcoll}
\end{equation}
with the same inflated radius
$r_\mathrm{eff}=r_\mathrm{safe}+k_\mathrm{b}\sigma(z)+\beta(z)$ used by
the barrier. The planner blends toward the best primitive only in
proportion to the policy command's collision chance, so a safe command
passes through.

The barrier is the last gate~\cite{ames2019,oleynikova2017}. For each
sector and memory token,
\begin{equation}
h_i = z_i - r_\mathrm{eff}(z_i),\qquad
r_\mathrm{eff}(z) = r_\mathrm{safe} + k_\mathrm{b} \sigma(z) + \beta(z),
\label{eq:heff}
\end{equation}
The keep-out radius $r_\mathrm{safe}$ is set from the airframe.
The coefficient $k_\mathrm{b}$ scales the fitted spread $\sigma(z)$
(we use one-and-a-half standard deviations, about $87\%$ of a Gaussian
residual); $k_\mathrm{m}=1$ in~\eqref{eq:floormask} is a one-$\sigma$
floor label and is a different job. Numerical values are in
Table~\ref{tab:hyper}. The sector normal $\bn_i$ points toward the
obstacle, so $\dot z_i=-\bv_b^\top\bn_i$. Then
\begin{equation}
\dot h_i = -\bigl(1-r'_\mathrm{eff}(z_i)\bigr)\,\bv_b^\top\bn_i,
\label{eq:hdot}
\end{equation}
with $r'_\mathrm{eff}(z)=2\kappa k_\mathrm{b} z+\beta_1$. Over the
influence range of the barrier, $|r'_\mathrm{eff}|$ is below $0.02$, so
we take $\dot h_i=-\bv_b^\top\bn_i$. Deficits
$\delta_i=\max\{0,-\gamma_i h_i+\bv_b^\top\bn_i\}$ are aggregated with a
soft-min into one correction on $\bv_b$. The planner scores lagged
velocity~\eqref{eq:lag}; the barrier is applied to the velocity
\emph{command} as if the inner loop were instant---a relative-degree
mismatch we do not compensate. Near the goal, barrier authority is
tapered so the vehicle can still arrive.

\subsection{Policy, reward, and training}\label{sec:reward}
The navigation policy is a Markov decision process. The state
$\mathbf{s}_t\in\mathbb{R}^{50}$ stacks the five ranges, a short
memory summary, the planner decision, pose, velocity, and the goal
vector---not a raw image. The action is
$\bu_t=(u_{fb},u_{lr},u_{\psi})\in[-1,1]^3$ as in~\eqref{eq:action}.
The objective is to maximise the expected discounted return
$\mathbb{E}[\sum_t \gamma_{\mathrm{PPO}}^t r_t]$ with
$\gamma_{\mathrm{PPO}}=0.995$.

We use proximal policy optimization
(PPO)~\cite{schulman2017}. Actor and critic are separate multilayer
perceptrons, each with two hidden layers of $256$ units (LayerNorm;
$\tanh$ on the actor, ReLU on the critic). There is no visual encoder
on this policy: Depth Anything~V2 is frozen, and only the $50$-dimensional
vector is learned.

The scalar reward $r_t$ combines progress toward the goal, heading
alignment, a terminal goal bonus, a collision penalty, a quadratic
clearance cost~\cite{zhou2019}, control smoothness, and a kinematic
deceleration term that penalizes closing speed that cannot be stopped
in the remaining distance,
\begin{equation}
r_\mathrm{dec} = -c_d \max\!\big\{0,\ v_{x} - \sqrt{2 a_{\max}(d-d_\mathrm{goal})}\big\}.
\label{eq:decel}
\end{equation}
An earlier penalty on forward command near the goal taught the vehicle
to stop short; terminal-approach failures in clutter fall to $1.3\%$ of
episodes (Fig.~\ref{fig:modes}).

Training data are on-policy rollouts in the randomized rooms of
Section~\ref{sec:problem} (no offline demonstration set). Eight parallel
simulators run a density curriculum from empty to cluttered rooms.
PPO uses $4.0\times10^6$ environment steps, $n_\mathrm{steps}=2048$ per
update, batch size $256$, five epochs, and a cosine learning-rate
schedule. Depth Anything~V2 runs on a GPU at $24$\,Hz; PPO updates on
the $50$-dimensional vector are cheap on the same workstation. Mean
evaluation return rises over the $4$ million steps for all three seeds.
A DroNet-style convolutional policy on raw RGB is a separate
image-to-command baseline. Simulation constants used in this
study are listed with the results (Table~\ref{tab:hyper}).

\section{Results}\label{sec:results}

\subsection{Protocol}
Evaluation is deterministic. Three independently trained seeds ($101$,
$202$, $303$) of $100$ episodes are pooled to $n{=}300$.
Table~\ref{tab:main} reports the pooled goal-reaching rate and
$\sigma_\mathrm{s}$, the spread of the three seed rates. We do not
report a pooled $p$-value: episodes within a seed share a policy.

A \emph{contact step} is any $48$\,Hz tick in contact. The $2.7$ in
Table~\ref{tab:main} is the mean of that count. A \emph{first-contact
event} is the start of a bout; Fig.~\ref{fig:bearings} has $94$ such
events in clutter ($0.31$ per episode), not $2.7$. Most contact steps
sit on failed flights ($8.0$ steps per failure versus $0.67$ on flights
that reach the goal; $82\%$ of all contact steps).

The \emph{DroNet-style RGB} policy is the raw-image baseline of
Section~\ref{sec:related}, trained in the same cluttered rooms.
\emph{Nominal CBF} is not a textbook barrier that only needs a few
hand-set parameters and no learning. It is the same PPO policy with a
keep-out on the five camera ranges, but those ranges are treated as
exact: no frozen calibration, memory, or chance-constrained primitives,
and a different reward. Both stacks are trained, so the drop on unseen
layouts is a train/test gap for each of them.

\begin{table}[t]
\caption{Constants used in this simulation. Fitted rows are least-squares
on held-out obstacle pixels.}
\label{tab:hyper}
\centering
\setlength{\tabcolsep}{3.0pt}
\scriptsize
\begin{tabular}{@{}lll@{}}
\toprule
Symbol & Value & Role \\
\midrule
$a,b$ & $0.77$, $0.07$\,m & fitted affine \\
$\sigma_0,\kappa$ & $0.201$\,m, $0.0121$ & fitted $\sigma(z)$ \\
$\beta_0,\beta_1$ & $0.135$\,m, $-0.015$ & fitted bias \\
$k_\mathrm{m}$, $k_\mathrm{b}$ & $1.0$, $1.5$ & floor label; CBF keep-out \\
$r_\mathrm{safe}$, $h_m$ & $0.20$\,m, $0.12$\,m & airframe; low-obstacle mask \\
$N,M,T$ & $5$, $24$, $2.5$\,s & sectors, primitives \\
$\tau_v$, $\tau$ & $0.25$\,s, $1.2$\,s & velocity lag; memory life \\
$\gamma,z_\mathrm{inf}$ & $1.1$, $0.50$\,m & CBF class-K, influence \\
$\lambda_{\max},d_r$ & $0.90$, $0.90$\,m & planner blend, goal taper \\
$s_d$ & $2$ steps & depth hold ($24$\,Hz) \\
\bottomrule
\end{tabular}
\vspace{-4pt}
\end{table}

\subsection{Navigation performance}
\begin{figure*}[t]
\centering
\includegraphics[width=0.70\textwidth]{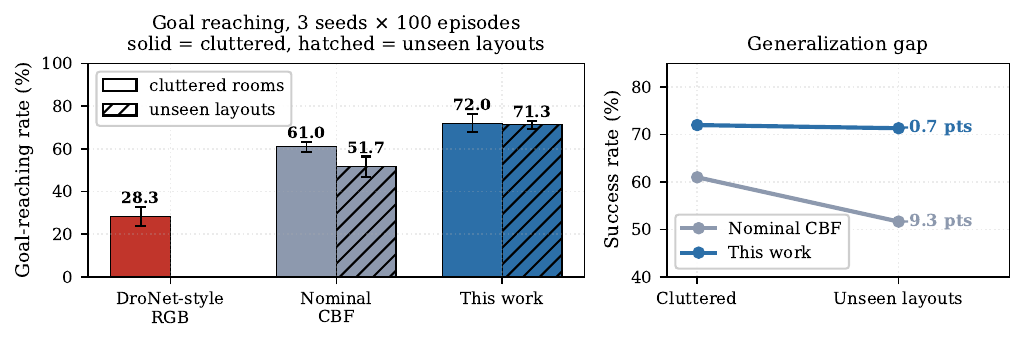}
\vspace{-6pt}
\caption{Goal-reaching rates (3 seeds $\times$ 100 episodes). Solid:
cluttered; hatched: unseen. Error bars: across-seed $\sigma_\mathrm{s}$.
Nominal CBF: learned PPO with an exact-range keep-out.}
\label{fig:success}
\end{figure*}

\begin{figure*}[t]
\centering
\includegraphics[width=0.82\textwidth]{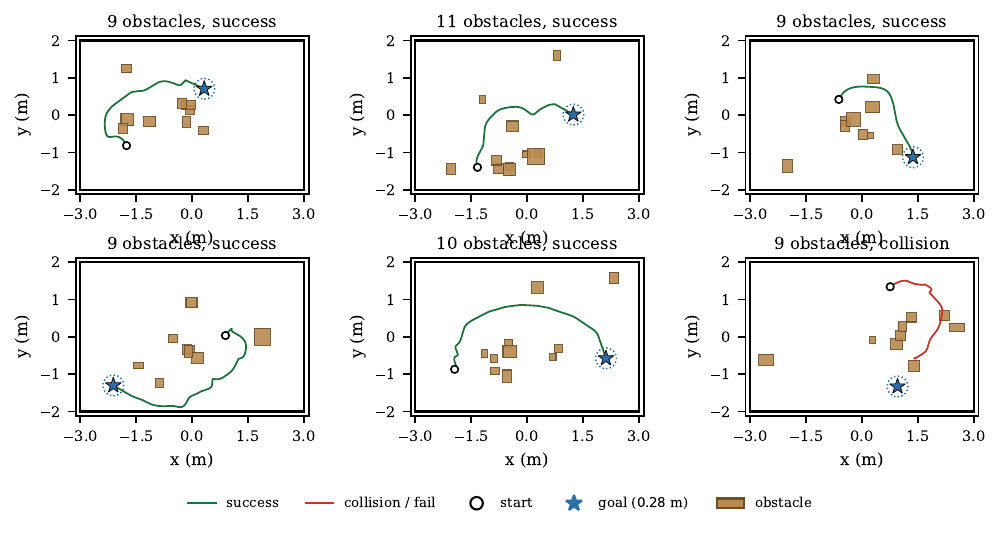}
\vspace{-6pt}
\caption{Six cluttered flights. Green: goal reached; red: collision.
Start heading is often opposite the goal. Brown: obstacle footprints,
never given to the vehicle.}
\label{fig:traj}
\end{figure*}

In clutter the stack reaches the goal in $72.0\%$ of episodes
($\sigma_\mathrm{s}=4.2$; seeds $75$, $75$, $66$) against $61.0\%$ for
the nominal CBF and $28.3\%$ for DroNet-style RGB. Collision-free
arrivals are $64.7\%$, $52.7\%$, and $17.0\%$. On unseen layouts, goal
reaching is $71.3\%$ ($\sigma_\mathrm{s}=1.9$) versus $51.7\%$; the drop
off the training layouts is $0.7$ points here and $9.3$ for the nominal
CBF. Mean contact steps fall from $4.2$ to $2.7$ because failed
lock-ins are shorter, not because successful episodes are colliding.
Fig.~\ref{fig:success} and Fig.~\ref{fig:traj} show rates and example
flights.

\begin{table}[t]
\caption{Pooled $n{=}300$. Goal: arrives at the commanded position.
$\sigma_s$: spread of the three seed rates. Coll.-free: goal with zero
contact. Steps/ep: mean ticks in contact. First-contact events
(Fig.~\ref{fig:bearings}) are $0.31$ per cluttered episode, not $2.7$.}
\label{tab:main}
\centering
\setlength{\tabcolsep}{2.2pt}
\scriptsize
\begin{tabular}{@{}lccccc@{}}
\toprule
Method & Goal (\%) & $\sigma_s$ & Seeds & Coll.-free & Steps/ep \\
\midrule
\multicolumn{6}{@{}l}{\emph{Cluttered rooms}}\\
DroNet-style RGB   & $28.3$ & $4.6$ & $30$, $22$, $33$ & $17.0$ & $10.0$ \\
Nominal CBF        & $61.0$ & $2.4$ & $58$, $64$, $61$ & $52.7$ & $4.2$ \\
\textbf{This work} & $\mathbf{72.0}$ & $4.2$ & $75$, $75$, $66$ & $64.7$ & $2.7$ \\
\midrule
\multicolumn{6}{@{}l}{\emph{Unseen layouts}}\\
Nominal CBF        & $51.7$ & $4.7$ & $55$, $45$, $55$ & $45.0$ & $4.4$ \\
\textbf{This work} & $\mathbf{71.3}$ & $1.9$ & $70$, $74$, $70$ & $65.7$ & $3.2$ \\
\bottomrule
\end{tabular}
\vspace{-4pt}
\end{table}

\subsection{Where leftover collisions come from}
\begin{figure*}[t]
\centering
\subfloat[First-contact events.]{%
  \includegraphics[width=0.38\textwidth]{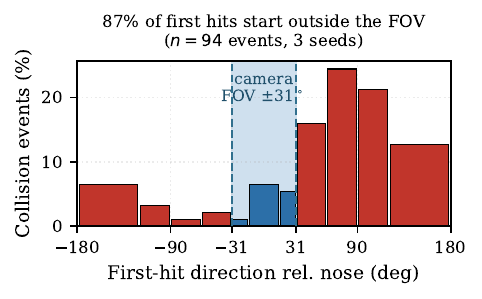}%
  \label{fig:bearings}}
\hfill
\subfloat[Failure decomposition.]{%
  \includegraphics[width=0.38\textwidth]{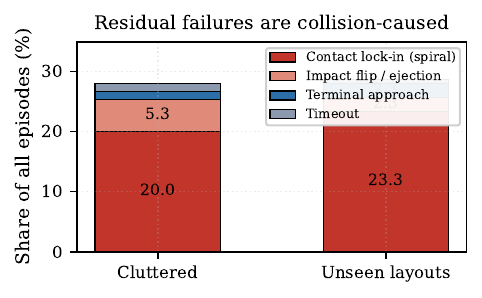}%
  \label{fig:modes}}
\vspace{-4pt}
\caption{(a)~$94$ events ($0.31$ per episode), not $2.7$ contact-steps/ep.
Shaded: camera FOV. $87\%$ start outside that view. (b)~Of episodes that
do not reach the goal, $90\%$ are collision outcomes.}
\end{figure*}

Of the $28\%$ of cluttered episodes that miss the goal, $90\%$ are
collision outcomes (Fig.~\ref{fig:modes}): contact lock-in $20.0\%$,
impact flip or ejection $5.3\%$, terminal approach $1.3\%$. Reaching the
goal does not require a hit: $194$ of $216$ goal-reaching flights have
zero contact.

Of $94$ first-contact events, $87\%$ begin outside the camera's
$\pm31^\circ$ field of view (Fig.~\ref{fig:bearings}). The error model
and the live barrier can only act on what the camera currently sees, so
they cannot stop a sideswipe that was never in the image. The drop in
contact \emph{steps} ($4.2\to 2.7$) is lock-in duration on failed
flights. What the shared model can do is inflate keep-out on the $13\%$
of onsets that start in view, and remember an obstacle that was seen
and then left the frame. Capping lateral speed halved goal reaching:
sideways motion is how the policy avoids boxes and how it hits what it
cannot see.

\section{Conclusion}

Indoor GPS-denied inspection asks a small quadrotor to reach a commanded
position through unknown clutter without stereo, a depth camera, or
LiDAR. This paper presented a layered stack that uses only a forward
monocular RGB camera: Depth Anything~V2 provides metric depth, five
range readings summarise the view, a PPO policy proposes a velocity, and
a shared depth-error model drives a short memory, a motion-primitive
planner, and a control-barrier filter so free space stays explicit.

The main results, in simulation, are: the stack reaches the goal in
$72.0\%$ of cluttered flights ($64.7\%$ with zero contact), versus
$28.3\%$ ($17.0\%$) for a policy trained on raw RGB images and $61.0\%$
($52.7\%$) for a keep-out that treats camera ranges as exact. On
environments never seen in training, goal reaching remains $71.3\%$.
Most leftover first contacts start outside the camera field of view.
This is a simulation study: pose and the goal are assumed known,
obstacles are static, and Depth Anything~V2 runs on a GPU companion.
Useful next steps are a one-factor ablation of memory versus inflation,
a wider field of view, and bringing the same stack onto a
companion-equipped aircraft~\cite{tayal2024}.

\section*{Acknowledgment}
This work is partially supported by the U.S. Army (DEVCOM) and the
NVIDIA Academic Grant Program.

The authors used Grok, accessed through Cursor, to assist with language
editing and rephrasing in the abstract and Sections~I--VI. The tool was
not used to generate research ideas, methods, data, experimental
results, equations, figures, or references. All technical content and
AI-assisted revisions were independently reviewed and verified by the
authors, who take full responsibility for the manuscript.

\bibliographystyle{IEEEtran}
\bibliography{references}

\begin{thebibliography}{10}
\providecommand{\url}[1]{#1}
\csname url@samestyle\endcsname
\providecommand{\newblock}{\relax}
\providecommand{\bibinfo}[2]{#2}
\providecommand{\BIBentrySTDinterwordspacing}{\spaceskip=0pt\relax}
\providecommand{\BIBentryALTinterwordstretchfactor}{4}
\providecommand{\BIBentryALTinterwordspacing}{\spaceskip=\fontdimen2\font plus
\BIBentryALTinterwordstretchfactor\fontdimen3\font minus
  \fontdimen4\font\relax}
\providecommand{\BIBforeignlanguage}[2]{{%
\expandafter\ifx\csname l@#1\endcsname\relax
\typeout{** WARNING: IEEEtran.bst: No hyphenation pattern has been}%
\typeout{** loaded for the language `#1'. Using the pattern for}%
\typeout{** the default language instead.}%
\else
\language=\csname l@#1\endcsname
\fi
#2}}
\providecommand{\BIBdecl}{\relax}
\BIBdecl

\bibitem{arafat2023}
M.~Y. Arafat, M.~Alam, and S.~Moh, ``Vision-based navigation techniques for
  unmanned aerial vehicles: Review and challenges,'' \emph{Drones}, vol.~7,
  no.~2, p.~89, 2023.

\bibitem{weiss2011}
S.~Weiss, D.~Scaramuzza, and R.~Siegwart, ``Monocular-{SLAM}-based navigation
  for autonomous micro helicopters in {GPS}-denied environments,''
  \emph{Journal of Field Robotics}, vol.~28, no.~6, pp. 854--874, 2011.

\bibitem{santamaria2018}
A.~Santamaria-Navarro, G.~Loianno, J.~Sol{\`a}, V.~Kumar, and J.~Andrade-Cetto,
  ``Autonomous navigation of micro aerial vehicles using high-rate and low-cost
  sensors,'' \emph{Autonomous Robots}, vol.~42, pp. 1263--1280, 2018.

\bibitem{falanga2017}
D.~Falanga, E.~Mueggler, M.~Faessler, and D.~Scaramuzza, ``Aggressive quadrotor
  flight through narrow gaps with onboard sensing and computing using active
  vision,'' in \emph{Proc. {IEEE} Int. Conf. Robotics and Automation ({ICRA})},
  2017.

\bibitem{foehn2022}
P.~Foehn, E.~Kaufmann, A.~Romero, R.~Penicka, S.~Sun, L.~Bauersfeld,
  T.~Laengle, G.~Cioffi, Y.~Song, A.~Loquercio, and D.~Scaramuzza,
  ``Agilicious: Open-source and open-hardware agile quadrotor for vision-based
  flight,'' \emph{Science Robotics}, vol.~7, no.~67, p. eabl6259, 2022.

\bibitem{yang2024cvpr}
L.~Yang, B.~Kang, Z.~Huang, X.~Xu, J.~Feng, and H.~Zhao, ``Depth anything:
  Unleashing the power of large-scale unlabeled data,'' in \emph{Proc.
  {IEEE/CVF} Conf. Computer Vision and Pattern Recognition ({CVPR})}, 2024, pp.
  10\,371--10\,381.

\bibitem{yang2024}
L.~Yang, B.~Kang, Z.~Huang, Z.~Zhao, X.~Xu, J.~Feng, and H.~Zhao, ``Depth
  anything {V2},'' in \emph{Advances in Neural Information Processing Systems
  ({NeurIPS})}, vol.~37, 2024, pp. 21\,875--21\,911.

\bibitem{loianno2017}
G.~Loianno, C.~Brunner, G.~McGrath, and V.~Kumar, ``Estimation, control, and
  planning for aggressive flight with a small quadrotor with a single camera
  and {IMU},'' \emph{{IEEE} Robotics and Automation Letters}, vol.~2, no.~2,
  pp. 404--411, 2017.

\bibitem{loquercio2018}
A.~Loquercio, A.~I. Maqueda, C.~R. del Blanco, and D.~Scaramuzza, ``{DroNet}:
  Learning to fly by driving,'' \emph{{IEEE} Robotics and Automation Letters},
  vol.~3, no.~2, pp. 1088--1095, 2018.

\bibitem{ross2013}
S.~Ross, N.~Melik-Barkhudarov, K.~S. Shankar, A.~Wendel, D.~Dey, J.~A. Bagnell,
  and M.~Hebert, ``Learning monocular reactive {UAV} control in cluttered
  natural environments,'' in \emph{Proc. {IEEE} Int. Conf. Robotics and
  Automation ({ICRA})}, 2013, pp. 1765--1772.

\bibitem{loquercio2021}
A.~Loquercio, E.~Kaufmann, R.~Ranftl, M.~M{\"u}ller, V.~Koltun, and
  D.~Scaramuzza, ``Learning high-speed flight in the wild,'' \emph{Science
  Robotics}, vol.~6, no.~59, p. eabg5810, 2021.

\bibitem{kaufmann2020}
A.~Loquercio, E.~Kaufmann, R.~Ranftl, A.~Dosovitskiy, V.~Koltun, and
  D.~Scaramuzza, ``Deep drone racing: From simulation to reality with domain
  randomization,'' \emph{{IEEE} Trans. Robotics}, vol.~36, no.~1, pp. 1--14,
  2020.

\bibitem{florence2017}
P.~R. Florence, J.~Carter, and R.~Tedrake, ``Integrated perception and control
  at high speed: Evaluating collision avoidance maneuvers without maps,'' in
  \emph{Workshop on the Algorithmic Foundations of Robotics ({WAFR})}, 2016.

\bibitem{zhou2019}
B.~Zhou, F.~Gao, L.~Wang, C.~Liu, and S.~Shen, ``Robust and efficient quadrotor
  trajectory generation for fast autonomous flight,'' \emph{{IEEE} Robotics and
  Automation Letters}, vol.~4, no.~4, pp. 3529--3536, 2019.

\bibitem{oleynikova2017}
H.~Oleynikova, Z.~Taylor, M.~Fehr, R.~Siegwart, and J.~Nieto, ``Voxblox:
  Incremental {3D} {Euclidean} signed distance fields for on-board {MAV}
  planning,'' in \emph{Proc. {IEEE/RSJ} Int. Conf. Intelligent Robots and
  Systems ({IROS})}, 2017, pp. 1366--1373.

\bibitem{ames2019}
A.~D. Ames, S.~Coogan, M.~Egerstedt, G.~Notomista, K.~Sreenath, and P.~Tabuada,
  ``Control barrier functions: Theory and applications,'' in \emph{Proc.
  European Control Conference ({ECC})}, 2019, pp. 3420--3431.

\bibitem{tayal2024}
M.~Tayal, R.~Singh, J.~Keshavan, and S.~Kolathaya, ``Control barrier functions
  in dynamic {UAVs} for kinematic obstacle avoidance: A collision cone
  approach,'' in \emph{Proc. American Control Conference ({ACC})}, 2024.

\bibitem{schulman2017}
J.~Schulman, F.~Wolski, P.~Dhariwal, A.~Radford, and O.~Klimov, ``Proximal
  policy optimization algorithms,'' \emph{arXiv preprint arXiv:1707.06347},
  2017.

\bibitem{chikhaoui2022}
K.~Chikhaoui, H.~Ghazzai, and Y.~Massoud, ``{PPO}-based reinforcement learning
  for {UAV} navigation in urban environments,'' in \emph{Proc. {IEEE} Int.
  Midwest Symp. on Circuits and Systems ({MWSCAS})}, 2022, pp. 1--4.

\bibitem{bansal2019}
S.~Bansal, V.~Tolani, S.~Gupta, J.~Malik, and C.~J. Tomlin, ``Combining optimal
  control and learning for visual navigation in novel environments,'' in
  \emph{Proc. Conf. on Robot Learning ({CoRL})}, 2019.

\bibitem{zeng2019}
W.~Zeng, W.~Luo, S.~Suo, A.~Sadat, B.~Yang, S.~Savarese, and R.~Urtasun,
  ``End-to-end interpretable neural motion planner,'' in \emph{Proc. {IEEE/CVF}
  Conf. Computer Vision and Pattern Recognition ({CVPR})}, 2019, pp.
  8652--8661.

\bibitem{zeng2020}
W.~Zeng, S.~Wang, R.~Liao, Y.~Chen, B.~Yang, and R.~Urtasun, ``{DSDNet}: Deep
  structured self-driving network,'' in \emph{Proc. European Conf. Computer
  Vision ({ECCV})}, 2020.

\bibitem{panerati2021}
J.~Panerati, H.~Zheng, S.~Zhou, J.~Xu, A.~Prorok, and A.~P. Schoellig,
  ``Learning to fly---a gym environment with {PyBullet} physics for
  reinforcement learning of multi-agent quadcopter control,'' in \emph{Proc.
  {IEEE/RSJ} Int. Conf. Intelligent Robots and Systems ({IROS})}, 2021, pp.
  7512--7519.

\bibitem{ranftl2020}
R.~Ranftl, K.~Lasinger, D.~Hafner, K.~Schindler, and V.~Koltun, ``Towards
  robust monocular depth estimation: Mixing datasets for zero-shot
  cross-dataset transfer,'' \emph{{IEEE} Trans. Pattern Analysis and Machine
  Intelligence}, vol.~44, no.~3, pp. 1623--1637, 2022.

\bibitem{nguyen2012}
C.~V. Nguyen, S.~Izadi, and D.~Lovell, ``Modeling {Kinect} sensor noise for
  improved {3D} reconstruction and tracking,'' in \emph{Proc. Int. Conf. on
  {3D} Imaging, Modeling, Processing, Visualization and Transmission
  ({3DIMPVT})}, 2012.

\end{thebibliography}

\end{document}